\documentclass{article}

\usepackage{microtype}
\usepackage{graphicx}
\usepackage{subcaption}
\usepackage{booktabs} % for professional tables

\usepackage{hyperref}

\usepackage[preprint]{icml2027}

\usepackage{amsmath}
\usepackage{amssymb}
\usepackage{mathtools}
\usepackage{amsthm}

\usepackage[capitalize,noabbrev]{cleveref}

\theoremstyle{plain}

\theoremstyle{definition}

\theoremstyle{remark}

\usepackage[textsize=tiny]{todonotes}

\icmltitlerunning{Do Loops Count as Reasoning Steps?
On the Nature of Recurrence in Pretrained Looped Language Models}

\begin{document}

\twocolumn[
  \icmltitle{Do Loops Count as Reasoning Steps?\\
On the Nature of Recurrence in Pretrained Looped Language Models}

  % the [accepted] option to the icml2027 package.


  \icmlsetsymbol{equal}{*}

  \begin{icmlauthorlist}
    \icmlauthor{Siqi Zhu}{uiuc}
    \icmlauthor{Zhanyang Jin}{uiuc}
    % \icmlauthor{Yi Zhao}{uiuc}
    \icmlauthor{Suozhi Huang}{pton}
    \icmlauthor{Jiaxuan You}{uiuc}
  \end{icmlauthorlist}

  \icmlaffiliation{uiuc}{University of Illinois Urbana Champaign}
  \icmlaffiliation{pton}{Princeton University}

  \icmlcorrespondingauthor{Siqi Zhu}{siqizhu4@illinois.edu}

  \icmlkeywords{Machine Learning, ICML}

  \vskip 0.3in
]



\printAffiliationsAndNotice{}  % no special notice (required even if empty)

\begin{abstract}
Looped language models scale test-time computation by repeatedly applying
a shared block of Transformer layers.
What does each loop compute in a pretrained language model?
We examine the next-token predictions and hidden states of open-weight
models after each loop and intervene on the hidden states.
We find that loops do not generally correspond one-to-one to reasoning steps.
A later loop refines an existing prediction far more often than it changes it: in every model it keeps the top-ranked token and raises its probability for 42\% to 68\% of generated tokens and replaces it for 3\% to 22\%.
Gains in reasoning accuracy saturate near the default loop count, and the most likely next token stabilizes whether the hidden state converges, drifts, or
cycles.
Late loops still build representations for later tokens, which non-looped
models build in their early layers.
In our experiments, extending a chain of thought (CoT) raises reasoning accuracy more than adding loops at matched compute.
Recurrence remains effective when reasoning length is constrained, and it allows the model
to generate fewer tokens without losing accuracy.
As predictions stabilize early, speculative decoding from early loops
reduces latency, and cross-loop KV sharing increases
throughput under a memory limit.
\end{abstract}

\section{Introduction}
\label{sec:intro}

Looped language models scale test-time computation in latent space by repeatedly applying a shared block of Transformer layers
\citep{dehghani2019universaltransformers, thinkingmachines2026introducing,
prairie2026parcaescalinglawsstable, zhu2026scalinglatentreasoninglooped,
geiping2025scalingtesttimecomputelatent, fishman2026dory104bloopednormalizedgpt}.
Recent work shows that more loops can improve reasoning accuracy while shortening the explicit chain of thought (CoT)
\citep{fishman2026dory104bloopednormalizedgpt, zhipu2026glm54}.
It is tempting to read each loop as a silent reasoning step, a CoT that the model never writes.
Yet what later loops compute remains unclear.

\begin{figure}[h]
  \centering
  \includegraphics[width=1\columnwidth]{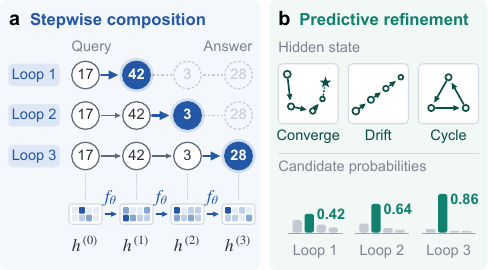}
  \caption{Two views of recurrence.
  \textbf{(a) Stepwise composition:} loops compute and reuse intermediate
  results, here with one reasoning step per loop of the shared
  block $f_\theta$ on the hidden state $h$.
  \textbf{(b) Predictive refinement:} loops improve the prediction for the next token by reweighting early candidates, while the hidden state
  may converge to a fixed point (star), drift, or cycle.}
  \label{fig:loopreasoning}
\end{figure}

Recurrence supports \textbf{stepwise composition},
where each loop builds on intermediate results computed by
earlier loops (\cref{fig:loopreasoning}a).
Theoretical analyses of looped Transformer expressivity
\citep{giannou2023loopedtransformersprogrammablecomputers,
yang2024loopedtransformersbetterlearning,
saunshi2025reasoninglatentthoughtspower}
and experiments on synthetic algorithmic and multi-hop tasks
\citep{fan2025loopedtransformerslengthgeneralization,
kohli2026loopthinkgeneralize,
fu2026discolooploopingdiscreteembeddings,
li2026scalingtensthousandstesttime}
show that shared layers can compute this way.
In pretrained language models, loops may also perform
\textbf{predictive refinement}, improving the next-token prediction by reweighting candidates that early loops favor
(\cref{fig:loopreasoning}b).
Mechanistic studies find that hidden states in looped
language models converge to fixed points
\citep{huang2026loopedmodelsrightii,
blayney2026mechanisticanalysisloopedreasoning} like deep equilibrium models \citep{bai2019deepequilibriummodels}.
Predictive refinement also matches prior findings
on how standard language models use depth
\citep{csordas2025languagemodelsusedepth,
hu2025affectseffectivedepthlarge,
queipodellano2026attentionsinkscompressionvalleys}.

Composition describes the computation inside the loops and
refinement the output, so one model can show both.
The distinction matters for test-time scaling. Can deeper recurrence substitute for a longer chain of thought?
Hidden-state convergence alone cannot answer it, as
predictions may change before the hidden state converges
or stabilize while it continues to evolve.
This leads to our central question:
\textbf{What does each loop compute in pretrained looped
language models?}

To answer this question, we study eight open-weight models from five families:
Ouro-1.4B \& Ouro-2.6B \cite{zhu2026scalinglatentreasoninglooped}, Huginn-0125-3.5B (Huginn) \cite{geiping2025scalingtesttimecomputelatent}, Parcae-770M (Parcae) \cite{prairie2026parcaescalinglawsstable}, Dory-1.0-4B (Dory) \cite{fishman2026dory104bloopednormalizedgpt}, and Inkling-2-Mini-Base (Inkling-B), Inkling-2-Mini (Inkling-F) \& TML-d24-varloop-research (Inkling-V) \cite{thinkingmachines2026introducing}.
We examine predictions and hidden states after each loop, intervene on
states and individual layer executions, and compare scaling the loop count
with scaling CoT length.
In the models studied, loops do not generally correspond one-to-one to reasoning steps. Our main findings are:
\begin{itemize}
  \setlength{\itemsep}{0pt}
  \item \textbf{Loops predominantly refine existing predictions.}
  In every model, a loop refines 42\% to 68\% of token predictions and changes the top-ranked token of 3\% to 22\%.
  Of the math answers that loops correct, at most 16\% first pass through an intermediate result.
  Later loops still read intermediate results, and reasoning accuracy saturates near the default loop count
  for short and long chains alike.
  \item \textbf{Late loops build representations for subsequent tokens.}
  Even when late loops rarely change the current token prediction,
  they continue to produce representations that subsequent tokens
  attend to, whereas non-looped models build them in their early layers.
  \item \textbf{Predictions stabilize under different latent dynamics.}
  The most likely next token stabilizes within the default loop count in six of the eight models while hidden
  states converge, drift, or cycle.
  Shared layers keep their attention entropy and update direction in every
  loop, while the way a loop passes its state to the next and the
  training schedule shape the trajectories.

  \item  \textbf{Recurrence complements CoT and enables efficient
    inference.}
    On Inkling-V, more loops improve reasoning accuracy under
  a token budget and reduce the length of a full CoT,
  while scaling CoT length offers a better accuracy--compute
  trade-off.
  The stability of early predictions enables self-speculative
  decoding to reduce latency at low concurrency, while cross-loop
  KV cache sharing improves throughput under memory constraints.
\end{itemize}

\section{Preliminary}
\label{sec:preliminary}

\paragraph{Looped language models.}
A looped language model has three parts: a prelude, a shared block
$f_\theta$ of $L$ Transformer layers, and a coda.
To predict the token given prefix $x$, it runs the shared block
$T$ times:
\begin{equation}
\label{eq:loop}
\begin{aligned}
  h^{(0)} &= \mathrm{Prelude}(x), \\
  h^{(t)} &= f_\theta\big(h^{(t-1)},\, e(x)\big), \quad t = 1,\dots,T, \\
  p_T(\cdot \mid x) &= \mathrm{softmax}\big(\mathrm{Coda}(h^{(T)})\big).
\end{aligned}
\end{equation}
Here $h^{(t)}$ is the hidden state at all positions after loop $t$.
The prelude and the coda may each add a few non-looped layers, and some
models re-inject the input representation $e(x)$ at every loop while
others read the input only through $h^{(0)}$.
Stopping the model after $t$ loops gives the next-token distribution
$p_t(\cdot \mid x)$, which we call the prediction after loop $t$, and its
most likely token is the top-1 prediction.

% \paragraph{Simulating chain-of-thought in latent space.}
% Consider a $k$-hop query $a = r_k \circ \dots \circ r_1(s)$, where each
% relation $r_i$ maps one entity to the next.
% Chain-of-thought solves it by writing every intermediate entity as a token,
% \begin{equation}
% \label{eq:cot}
%   z_0 = s, \qquad z_i = r_i(z_{i-1}), \qquad a = z_k,
% \end{equation}
% so each forward pass performs a single lookup.
% A looped model can run the same recursion without writing anything.
% Suppose the state at the answer position encodes the current entity and a
% step counter, $h^{(t)} = \phi(z_t, t)$.
% One pass of the block reads the counter, retrieves $r_{t+1}$ from the
% context by attention, and applies it:
% \begin{equation}
% \label{eq:stepwise}
%   f_\theta\big(\phi(z_{t}, t),\, e(x)\big) = \phi\big(r_{t+1}(z_{t}),\, t+1\big).
% \end{equation}
% The same weights serve every hop because the counter, not the layer index,
% selects the relation.
% After $k$ loops the state holds $z_k$, so loops play the role of CoT steps
% \citep{giannou2023loopedtransformersprogrammablecomputers,
% saunshi2025reasoninglatentthoughtspower}.
% If every position composes its partial result with that of a neighbor in
% parallel, the chain length resolved doubles per loop and
% $O(\log k)$ loops suffice
% \citep{saunshi2025reasoninglatentthoughtspower}.
% Either way, this view makes two testable predictions.
% The intermediate results $z_t$ become decodable from $h^{(t)}$ one after
% another, and the number of loops a problem needs grows with its reasoning
% depth $k$.

\paragraph{Simulating chain-of-thought in latent space.}
Consider a $k$-hop query $a = r_k \circ \dots \circ r_1(s)$ about a
subject $s$, where each relation $r_i$ maps one entity to the next.
Chain-of-thought solves this query by emitting every intermediate entity
$z_i = r_i(z_{i-1})$ as tokens, from $z_0 = s$ to $a = z_k$, so each
forward pass performs a single lookup.
A looped model can execute the same recursion without generating
these tokens.
Suppose the hidden state at the answer position encodes the current
entity and a step counter, $h^{(t)} = \phi(z_t, t)$.
Each pass of the shared block reads the counter, retrieves $r_{t+1}$
from the context via attention, and applies it:
\begin{equation}
\label{eq:stepwise}
  f_\theta\big(\phi(z_{t}, t),\, e(x)\big) = \phi\big(r_{t+1}(z_{t}),\, t+1\big).
\end{equation}
The same weights handle every hop because the step counter selects which relation to apply.
After $k$ loops, the state holds $z_k$, so loops play the role of CoT
steps \citep{giannou2023loopedtransformersprogrammablecomputers,
saunshi2025reasoninglatentthoughtspower}.
We call a computation that produces intermediate results and reuses them
\emph{stepwise composition}, and the recursion above its
\emph{one-hop-per-loop schedule}.
If every position instead
composes its partial result with that of another position along the chain,
the resolved chain length doubles per loop and $O(\log k)$ loops suffice
\citep{saunshi2025reasoninglatentthoughtspower}.
Under either schedule, more loops solve longer chains, as more CoT tokens
do.
% Under either mechanism, this view implies two testable predictions:
% intermediate states along the reasoning chain become progressively
% decodable from $h^{(t)}$ across loops, and the number of loops required
% grows with the reasoning depth $k$.

\paragraph{Predictive refinement.}
A loop can also improve a prediction that the model already holds.
It \emph{refines} a token prediction if the top-1 token stays while its
probability rises and the entropy falls, and \emph{changes} it if the
top-1 token differs.
For a numeric answer $y$ to a question $x$, let $p_t(y \mid x)$ be the
probability of writing exactly $y$ after $t$ loops.
Its \emph{initial preference} is $p_1(y \mid x)$ minus the mean of
$p_1(y \mid x')$ among questions $x'$ matched in dataset, answer length,
and number of steps, and its \emph{gain} is
$p_T(y \mid x) - p_1(y \mid x)$.
An answer shows \emph{refinement} if both are positive, and a
\emph{stepwise trace} if its top-1 answer equals an intermediate result of
the reference solution before it first equals $y$.

\paragraph{Convergence of repeated updates.}
Every loop applies the same map $f_\theta$ to the state, and one possible
limit of such an iteration is a fixed point
$h^\star = f_\theta(h^\star, e(x))$, a state that the map leaves unchanged
\citep{bai2019deepequilibriummodels}.
If $f_\theta$ is a contraction with factor $q < 1$, then $h^\star$ is unique and
$\lVert h^{(t)} - h^\star \rVert \le \tfrac{q}{1-q} \lVert h^{(t)} - h^{(t-1)} \rVert$,
so the latest step bounds the remaining distance to the fixed point,
which motivates measuring the relative state change
\begin{equation}
\label{eq:stepsize}
  \delta_t = \frac{\lVert h^{(t)} - h^{(t-1)} \rVert}{\lVert h^{(t-1)} \rVert}.
\end{equation}
With a non-zero $h^\star$, $\delta_t$ then tends to zero
\citep{huang2026loopedmodelsrightii,
blayney2026mechanisticanalysisloopedreasoning}, which is one way to
stabilize a prediction.
As $q$ is unknown for a pretrained block, a small $\delta_t$ alone does
not place the state near $h^\star$.

\section{Predictive Refinement and Stepwise Reasoning}
\label{sec:multihop}

\begin{figure}[t]
  \centering
  \includegraphics[width=0.9\columnwidth]{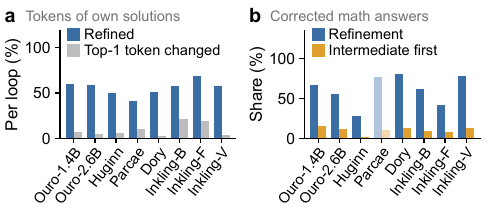}
  \caption{\textbf{A loop refines an existing prediction far more often
  than it changes it.}
  \textbf{(a)} Token predictions in each model's own solutions that a
  loop refines, and those whose top-1 token it changes.
  \textbf{(b)} Math answers corrected by loops that show refinement (the correct answer receives higher initial probability than on matched questions), and those that first pass through an
  intermediate result. Parcae (faded) corrects nine.}
  % \vspace{-10pt}
  \label{fig:refine}
\end{figure}

\begin{figure}[t]
  \centering
  \includegraphics[width=0.9\columnwidth]{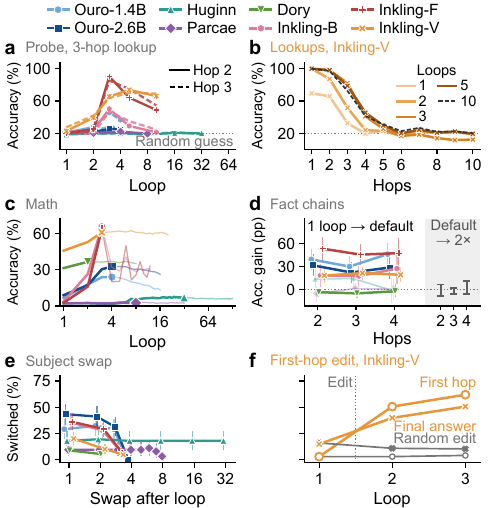}
  \caption{\textbf{Later loops read intermediate results, and gains in
  reasoning accuracy saturate near the default loop count.}
  \textbf{(a)} Probe accuracy for the second- and third-hop entities.
  \textbf{(b)} Lookup accuracy of Inkling-V by number of hops and loops.
  \textbf{(c)} Math accuracy, with markers at $T$ loops.
  \textbf{(d)} Accuracy gain from one loop to $T$ loops, and the
  range among models of the change from doubling $T$ (shaded). Faded models
  score close to random guessing.
  \textbf{(e)} Two-hop questions whose answer switches when the subject
  states of a paired question are swapped in after a given loop.
  \textbf{(f)} Questions whose first-hop and final answers follow an edit
  of the first-hop entity at loop 1. Grey: a random edit.}
  % \vspace{-10pt}
  \label{fig:multihop}
\end{figure}

We run all models at their default loop counts $T$:
4 loops for the two Ouro models, 32 for Huginn, 8 for
Parcae, 2 for Dory, and 3 for the three Inkling models.
Inkling-B and Inkling-F were trained with exactly three loops, Ouro with
a loss on the output of every loop, and the other four models with sampled
loop counts, one to five for Inkling-V.
Under the one-hop-per-loop schedule (\cref{eq:stepwise}), intermediate
results would appear one loop after another (\textbf{P1}), and
questions with more steps would need more loops (\textbf{P2}).
Models answer directly from a fixed prompt, so multi-step reasoning should occur within the model's latent computation rather than through CoT.
The tasks are lookups of one to ten hops over relations listed in the
prompt, 220 chains of two to four real-world facts
\citep{zhong2024mquakeassessingknowledgeediting}, and math word problems
with two to six solution steps from GSM8K
\citep{cobbe2021trainingverifierssolvemath} and SVAMP
\citep{patel2021nlpmodelsreallyable},
all described in \cref{app:setup}.

\paragraph{In every model, a loop refines far more token predictions
than it changes.}
Each model writes its own solutions to 48 GSM8K questions, and we record
the prediction of every token after each loop (\cref{fig:refine}a).
From loop 2 to loop $T$, a loop refines 42\% to 68\% of the
token predictions and changes the top-1 token of 3\% to 22\%.
In the solutions that Inkling-V writes to 663 questions, its two later
loops still refine 11\% and 9\% of the predictions when the top-1
probability must rise by at least five points, and change 4.8\% and 3.7\%.
Most of its 16,228 token changes involve lexical choices, and 6\%
involve a number or an arithmetic operator.

\paragraph{Answers corrected by loops mostly show refinement, and few
pass through an intermediate result (P1).}
On the 714 math questions, loops correct 50 to 452 answers per model and
9 in Parcae, each wrong after loop 1 and right after loop $T$
(\cref{fig:refine}b).
A stepwise trace, an intermediate result before the final answer,
appears in 2\% to 16\% of them.
In every model, at least four times as many corrected answers show
refinement.
The evidence is strongest in Dory and Inkling-V, where the initial
preference averages 10.0 and 8.2 points.
It averages about one point in Ouro-1.4B and Inkling-B, and its 95\%
interval includes zero in Ouro-2.6B, Huginn, and Inkling-F, so their
shares carry little evidence.
In the hidden state, a linear probe reads the second- and third-hop
entities of three-hop lookups in the same loops (\cref{fig:multihop}a).
In Inkling-V both rise together to 66\% and 64\% after three loops, and
in Inkling-F both jump from the random-guess level to above 85\% at the
third loop.
The same probe finds one hop per loop in a small looped Transformer
trained to take one hop per loop.

\paragraph{Later loops use intermediate reasoning results.}
After a given loop and every later one, we use activation patching
\citep{meng2022locatingeditingfactualassociations,
biran2024hoppingtoolateexploring} to replace the
subject-token states of a two-hop fact question with those of a question that uses the same
relations but has a different answer (\cref{fig:multihop}e).
Ouro-2.6B switches to the other answer in 43\% of questions when the swap
starts after loop 1, and still in 31\% when only its final loop computes
on the swapped states.
The three Inkling models show the same gradual decline, while in Huginn a
swap after loop 1 switches no more answers than a swap after the final
loop, and Parcae and Dory switch at most 11\%.
Later loops also read the result of the first hop, the bridge entity
(\cref{fig:multihop}f).
We ask Inkling-V who wrote \emph{Sin City} and then for the nationality of
``that entity'', and after loop 1 we add to the states of the first
question a steering vector \citep{rimsky2024steeringllama2contrastive}
that points from the original author to another.
The prompts that define the vector only name the two authors, so the
model has to compute the new nationality.
At loop 3, the model names the new entity in 109 of 176 questions
and chooses the answer that fits it in 89.
A random edit produces 7 and 18.

\paragraph{Longer chains need more loops only on in-context lookups
(P2).}
On lookups, three loops raise the three-hop accuracy of Inkling-V from
32\% to 82\% and its four-hop accuracy from 19\%, the random-guess level,
to 41\% (\cref{fig:multihop}b).
Fact chains and math questions show no such trend.
One loop already answers 139 of the 220 fact chains in Dory and 126 in
Inkling-V, where random guessing gives 44.
Across models, accuracy gains show no consistent increase with the number of hops
(\cref{fig:multihop}d).
In Ouro-1.4B, Ouro-2.6B, Inkling-F, and Inkling-B, the facts of these
chains gain more when asked alone as one-hop questions (30 to 65 points)
than the chains do (20 to 49), so their loops help recall a fact at
least as much as they help chain facts.
Inkling-V is the exception, as its facts gain 5 points and its chains 19.
Doubling $T$ changes accuracy by $-9$ to $+11$ points, and
every 95\% interval includes zero (shaded).
Math accuracy likewise peaks near the default (\cref{fig:multihop}c).
In five of the six models that answer more than a tenth of the math
questions, accuracy on four- to six-step solutions comes within a point
of its peak no later than accuracy on two-step solutions.
Loops do not generally correspond one-to-one to reasoning steps, and \cref{sec:scaling} further
explores whether loops can replace CoT reasoning.

\section{Predictions Stabilize Even When Hidden States Keep Moving}
\label{sec:fixedpoint}

\begin{figure*}[t]
  \centering
  \includegraphics[width=\textwidth]{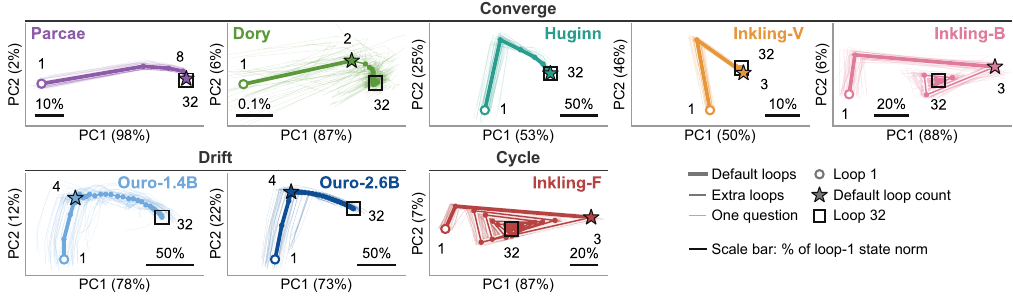}
  \caption{\textbf{Mean hidden state during 32 loops, projected on its first
  two principal components.} Models are grouped by the pattern of this path. Numbers are loop
  indices, and axis labels give the variance share of each component.}
  \label{fig:trajectory}
    % \vspace{-10pt}
\end{figure*}

\begin{figure}[t]
  \centering
  \includegraphics[width=0.9\columnwidth]{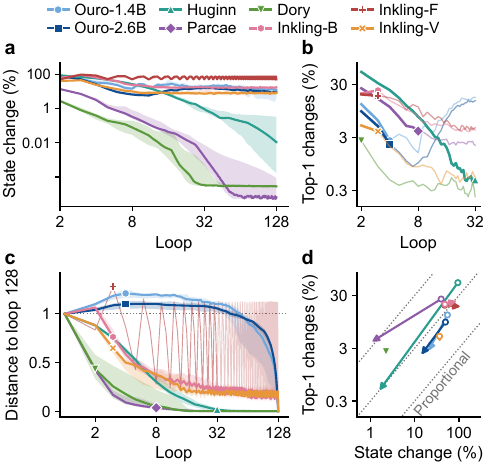}
  \caption{\textbf{Top-1 predictions stabilize within the default loop count whether the state converges, drifts, or cycles.}
  \textbf{(a)} Relative state change $\delta_t$ as median and interquartile range
  over prompts.
  \textbf{(b)} Change rate of top-1 predictions by loop.
  \textbf{(c)} Distance to the state at loop 128 relative to that of loop 1,
  zero at loop 128 by construction.
  \textbf{(d)} Change rate against relative state change from the first update
  (circle) to the last (arrowhead) within $T$ loops. Dotted lines
  show proportional change, and Dory has a single update.
  Markers in (b, c) show loop $T$, with thin lines beyond
  it.}
    \vspace{-10pt}
  \label{fig:dynamics}
\end{figure}

\begin{figure}[t]
  \centering
  \includegraphics[width=0.9\columnwidth]{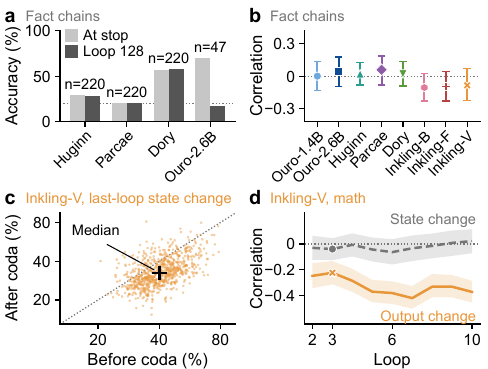}
  \caption{\textbf{Small state changes are an unreliable stopping criterion.}
  \textbf{(a)} Accuracy on the $n$ questions stopped once their relative state change
  stays below 5\% for three loops, at the stopping loop and at loop 128
  (dotted line: random guessing).
  \textbf{(b)} Correlation of the state change at $T$ loops with
  the net change in correct answers when $T$ is doubled, with 95\%
  intervals.
  \textbf{(c)} Last-loop state change before and after the coda, one dot per
  question.
  \textbf{(d)} Correlation of a correct answer with the change in the output
  distribution and with the relative state change, by loop.}
    \vspace{-10pt}
  \label{fig:settled}
\end{figure}

If the block were contractive (\cref{sec:preliminary}), the state would
converge (\textbf{P3}).
If convergence were what stabilizes predictions, they would settle only
once the state is nearly at rest (\textbf{P4}), which contraction alone
does not imply.
To see whether the state approaches a fixed point, we run each model on
16 prompts for 128 loops and measure the \textbf{relative state change} $\delta_t$
(\cref{eq:stepsize}).
Each model also writes its own answers to math questions, where we measure
the relative state change and the \textbf{change rate}, the share of generated tokens
whose top-1 prediction changes at a loop.

\paragraph{The state converges, drifts, or cycles (P3).}
Projected on its first two principal components, the mean state of each
model traces one of three shapes (\cref{fig:trajectory}), which the relative
state change quantifies (\cref{fig:dynamics}a).
Dory, Parcae, and Huginn \emph{converge} within these 128 loops: their
state change falls toward zero, and by loop 37 their distance to the
state at loop 128 is below 1\% of what it was at loop 1 (\cref{fig:dynamics}c).
The two Ouro models \emph{drift}: at loop 64 a loop still moves their
state by more than a tenth of its norm, and this distance is still above
90\%.
Inkling-F approximately \emph{cycles}: it moves by about half its norm or
more in every loop, yet ends up only 13\% of its norm away from where it
stood three loops earlier.
Inkling-V and Inkling-B converge in their mean path, while individual
positions still move by about 8\% and 16\% per loop.

\paragraph{Top-1 predictions stabilize within the default loop count
whether the state converges, drifts, or cycles (P4).}
In six of the eight models, loop $T$ changes the
top-1 prediction of only 0.5\% to 4.0\% of tokens (\cref{fig:dynamics}b).
In that loop the state moves by 1\% in Parcae, 20\% in Ouro-1.4B, and
37\% in Inkling-V (\cref{fig:dynamics}d), and both Ouro states are then
farther from their state at loop 128 than after loop 1
(\cref{fig:dynamics}c), so stable predictions do not need a converged
state.
Inkling-F and Inkling-B are less stable, as their third loop still changes
18\% and 23\% of tokens.
By loop 32 these rates fall to 5\% and 4\%, although each loop still moves
the cycling state of Inkling-F by 35\%.
Beyond $T$ loops, the change rate of the two Ouro models climbs
back to 15\% or more at loop 32.

\paragraph{Small state changes are an unreliable stopping criterion.}
We run all eight models on the 220 fact chains for 128 loops and stop
each question once the state change has stayed below 5\% for three consecutive
loops (\cref{fig:settled}a).
The rule stops every question of Huginn, Parcae, and Dory, yet 157, 176,
and 92 of their answers are still wrong at loop 128.
For Ouro-2.6B it stops 47 questions between loops 10 and 21.
Of these, 33 are answered correctly at the stop and 35 at the default four
loops, and all 47 answers change again later.
In the other four models it stops at most 7 questions.
Nor does the state change tell which questions more loops would help, as its
correlation with the net change in correctness when the loop count is
doubled stays between $-0.11$ and $0.06$ (\cref{fig:settled}b).
Measuring after the coda changes little, as the last loop of Inkling-V
still moves that state by 33\% of its norm, against 40\% before it
(\cref{fig:settled}c).
On its math questions, a larger change in the output
distribution accompanies a wrong answer at every loop, with a
correlation of $-0.22$ at the default setting against $-0.04$ for the state change
(\cref{fig:settled}d).

\section{Computation Within and Across Loops}
\label{sec:training}

\begin{figure*}[t]
  \centering
  \includegraphics[width=\textwidth]{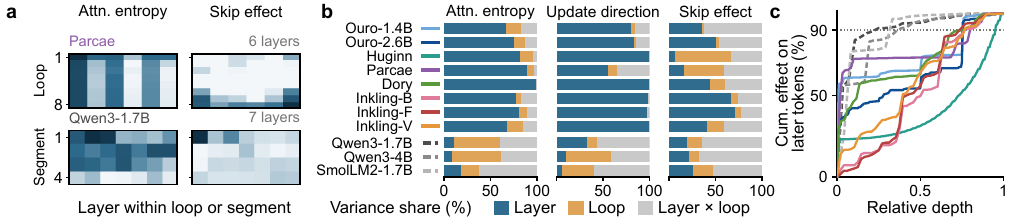}
  \caption{\textbf{Layers keep their attention and update statistics
  in every loop, and late loops build representations for later tokens.}
  \textbf{(a)} Attention entropy and skip effect in each loop $\times$
  layer cell of Parcae and each segment $\times$ layer cell of Qwen3-1.7B,
  darker being higher within a map.
  \textbf{(b)} Variance of each measure among cells, explained by layer,
  loop, and their interaction.
  \textbf{(c)} Cumulative effect on later tokens of skipping one layer
  execution, in execution order from the first (relative depth 0) to the
  last (1).}
  \label{fig:layers}
    \vspace{-10pt}
\end{figure*}

\begin{figure}[t]
  \centering
  \includegraphics[width=0.9\columnwidth]{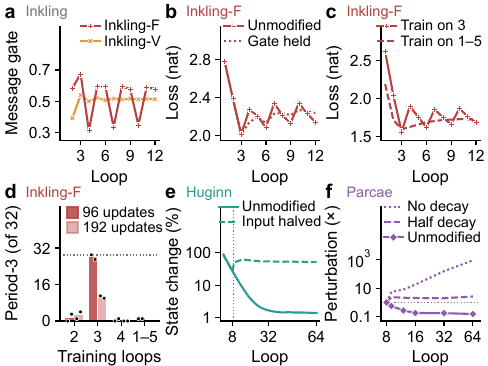}
  \caption{\textbf{Cross-loop connections and the training loop schedule
  shape the state dynamics.}
  \textbf{(a)} Mean gate that admits the previous loop's message.
  \textbf{(b)} Loss by loop with this gate kept from dropping at every third loop.
  \textbf{(c, d)} After further training on the loop counts shown, loss by
  loop and the number of questions (of 32) whose state repeats every three
  loops (Period-3).
  Dots are seeds, and the dotted line is the unmodified model.
  \textbf{(e)} Relative state change when the re-injected input is halved from loop 9
  on.
  \textbf{(f)} Relative size of a perturbation added at loop 8 under
  weaker state decay.}
  \label{fig:steering}
    % \vspace{-10pt}
\end{figure}

We call one execution of layer $\ell$ in loop $t$ a \emph{cell}, and
characterize each cell using \textbf{attention entropy},
\textbf{update direction} (the cosine between its update and its
input), and \textbf{skip effect} (the loss added when
the cell passes its input through unchanged).
For each measure, we split its variance among the $T \times L$ cells into
parts explained by the layer, by the loop, and by their interaction, $m_{t,\ell} = \mu + a_\ell + b_t + c_{t,\ell}$.
A layer share near 100\% means the same value in every loop.
For reference, we split three non-looped LLMs, Qwen3-1.7B and Qwen3-4B
\citep{yang2025qwen3technicalreport} and SmolLM2-1.7B
\citep{allal2025smollm2smolgoesbig}, into four depth segments treated
like loops.

\paragraph{Shared layers keep their attention entropy and update direction
in every loop, while their skip effect depends on the loop.}
On a grid of loops by layers, the attention entropy of Parcae
forms vertical stripes, one shade per layer in every loop, whereas the
segments of Qwen3-1.7B show none (\cref{fig:layers}a).
The first loop alone starts from the prelude output.
Without it, the layer share exceeds 95\% for attention entropy and 97\% for
update direction in the seven models with more than two loops, and with it
the share stays above half (\cref{fig:layers}b).
In the non-looped LLMs, the position of a layer inside its segment explains
at most 18\% for attention entropy and a third for update direction.
What a cell contributes depends on its loop.
In the same grid, the skip effect of Parcae runs in horizontal bands that
cut through the stripes, near zero in the first five loops and largest in
the last.
In the looped models, the interaction of layer and loop explains 23\% to
62\% of the variance in skip effect, which for Ouro-1.4B reaches the 53\%
to 68\% of the non-looped LLMs.

\paragraph{Late loops build representations for later tokens after the current prediction has stabilized.}
Late layers of non-looped LLMs mostly sharpen the current prediction and
leave little that later tokens read
\citep{csordas2025languagemodelsusedepth}, and late loops, which rarely
change the top-1 prediction, might do the same.
We skip a cell only on the first part of a text and score
the predictions on the rest, so that the added loss isolates what the cell
leaves for later tokens (\cref{fig:layers}c).
In the non-looped references, 90\% of the cumulative effect is reached by
a relative depth of 0.25 to 0.39, and in the looped models only by 0.75
to 0.95.
The last loop alone accounts for 24\% to 35\% of it in Dory, the two Ouro
models, and the three Inkling models.
We restrict the intervention to positions where the last two loops predict the same token. Even at these positions, skipping the final loop increases the loss on subsequent tokens, particularly in Dory and Ouro.

\paragraph{Cross-loop connections and the training schedule shape the state dynamics.}
What accounts for the different hidden-state dynamics across models? We examine cross-loop connections and training schedules.
\emph{Message gate.}
Each shared layer of Inkling admits a message from its previous loop
through a learned gate, which in Inkling-F drops from about 0.6 to 0.3
at every third loop, in step with the cycle, and in Inkling-V stays
flat (\cref{fig:steering}a).
When we keep the gate of Inkling-F from dropping, the relative state change at
late loops falls from 68.2\% to 30.0\% and the dips in the loss nearly
flatten (\cref{fig:steering}b), although every state still lies closest to
where it stood three loops earlier.
\emph{Training schedule.}
Inkling-F and Inkling-V share an architecture but saw different loop counts
during training, so we continue training Inkling-F under several
schedules.
With three loops at every update, the loss still jumps past three
loops (\cref{fig:steering}c), and the state of 27 to 29 of 32 questions still repeats every three loops after 96 updates, and of 10 or 11 after 192 (\cref{fig:steering}d).
With one to five loops mixed, the one-loop loss falls to 2.19, from 2.62
after three-loop training, the loss rises smoothly past three
loops, and the cycle remains in 1 of 32 questions.
Training on two or on four loops leaves it in at most 4 questions.
\emph{Input re-injection.}
Huginn re-injects the input at every loop, and halving this input from
loop 9 on raises its state change at late loops from under 2\% to more than 50\%
(\cref{fig:steering}e).
\emph{State decay.}
Parcae decays the previous state before each loop.
With the decay, a 1\% perturbation added at loop 8 shrinks to 0.16 of its
size by loop 64, and without it grows about 900-fold
(\cref{fig:steering}f).

\section{Recurrence and Test-Time Scaling}
\label{sec:scaling}

\begin{figure}[t]
  \centering
  \includegraphics[width=0.8\columnwidth]{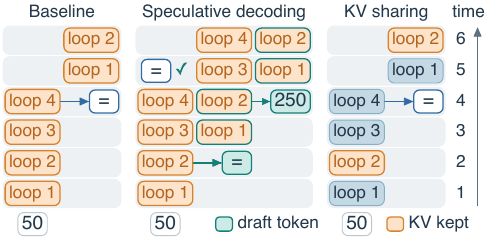}
  \caption{\textbf{Speculative decoding shortens the time per token, and
  KV sharing shrinks the cache.}
  Decoding with a four-loop model, with one column per token and time
  running upward.
  In the baseline, every loop keeps its KV cache (orange) and the next
  token starts after loop 4.
  With speculative decoding, loop 2 proposes a draft of the next token,
  whose first two loops (green outlines) run alongside loops 3 and 4 of
  the current token before loop 4 confirms it (check mark).
  With KV sharing, each token keeps only its loop-2 KV cache, which every
  loop of later tokens reads.}
  \vspace{-10pt}
  \label{fig:infra}
\end{figure}

\begin{figure}[t]
  \centering
  \includegraphics[width=0.9\columnwidth]{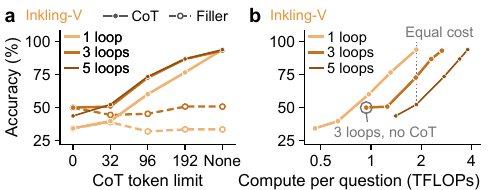}
  \caption{\textbf{Loops help a short CoT, and a longer CoT gives the
  better trade-off between accuracy and compute.}
  \textbf{(a)} Math accuracy of Inkling-V after a CoT of limited length,
  with one, three, or five loops per token.
  Dashed lines replace the CoT with as many filler tokens (dots).
  \textbf{(b)} The same accuracy against the FLOPs spent per question on
  the prompt, CoT, and answer. The dotted line joins settings of equal
  cost, and the circle marks the one setting with more loops that no
  cheaper one-loop setting matches.}
  \vspace{-10pt}
  \label{fig:efficiency}
\end{figure}

\begin{figure}[t]
  \centering
  \includegraphics[width=0.9\columnwidth]{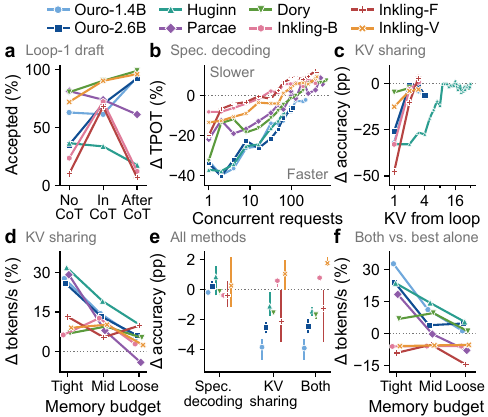}
  \caption{\textbf{Speculative decoding reduces latency at low concurrency,
  and KV sharing raises throughput under a memory limit.}
  Unless noted, $\Delta$ is relative to the baseline of \cref{fig:infra}.
  \textbf{(a)} Acceptance of a loop-1 draft for a
  direct answer (No CoT), the words of a reference solution (In CoT), and
  the final result that ends this solution (After CoT).
  \textbf{(b)} Median time per output token (TPOT) with speculative
  decoding.
  \textbf{(c)} Accuracy when later tokens read the KV cache of a single
  loop.
  \textbf{(d)} Throughput at equal memory under three budgets per model with KV sharing.
  \textbf{(e)} Accuracy by method, as mean and range over the budgets.
  \textbf{(f)} Throughput with both methods, relative to the better
  individual method. Parcae, which solves about 1\% of these questions, is
  left out of (c, e).}
  \vspace{-10pt}
  \label{fig:serving}
\end{figure}

\paragraph{More loops improve accuracy under tight token budgets and reduce reasoning length.}
Inkling-V writes a CoT before answering 128 GSM8K questions, and we vary
the limit on CoT length and the loops per token, which stay within the one
to five loops of its training (\cref{fig:efficiency}a).
Without a CoT, three loops answer 64 questions, five loops 56, and one
loop 44.
Of the 84 questions that one loop misses, three loops recover 23 and an unrestricted
CoT 78.
Under a 192-token limit, three loops answer 111 and one loop 98.
Without a limit, they answer 119 and 120 questions, and the model writes
173 CoT tokens per question with three loops and 260 with one.
The CoT content remains the main source of accuracy, as replacing each CoT with as many filler
tokens (dots) \citep{pfau2024letsthinkdotdot} leaves one loop at 43 correct
answers and three loops at 65.
A longer CoT also gives the better trade-off between accuracy and
compute, which we count in FLOPs summed over all tokens of a
question (\cref{fig:efficiency}b).
Of the ten settings with three or five loops, nine are matched or beaten by
a one-loop setting that costs fewer FLOPs.
The exception is three loops without a CoT, with 64 questions at 0.94
TFLOPs against 51 for the best cheaper one-loop setting.
At 1.87 TFLOPs, one loop without a limit answers 120 questions and five
loops under a 32-token limit 67.

\paragraph{Early-loop drafts reduce latency at low concurrency.}
If later loops mostly confirm what an early loop favors, the coda can read
a draft token from that loop for the remaining loops to verify, which is
self-speculative decoding
\citep{leviathan2023fastinferencetransformersspeculative,
elhoushi2024layerskipenablingearlyexit,
cho2026loopspecpipelinedselfspeculativedecoding,zhu2026loopfillpipelinedmultitokenspeculative} (\cref{fig:infra}).
The \textbf{acceptance} of a loop-1 draft, the probability mass its output
distribution shares with that at $T$ loops, is 93\% to 99\%
for the final result in Ouro, Dory, and Inkling-V when a reference
solution precedes it, and 35\% to 81\% when the model answers
directly (\cref{fig:serving}a).
We serve all eight models at constant concurrency, each request writing a
GSM8K solution.
Drafts are read at loop $\lceil T/2 \rceil$ and verified at loop $T$,
which confirms 92\% to 98\%.
For a single request, the median time per output token (TPOT) falls by
8\% to 37\% (\cref{fig:serving}b).
At the largest concurrency that fits in 120~GiB with and without
speculative decoding, it falls by 2\% to 8\% for Huginn and the two Ouro models,
and Dory, Parcae, and the three Inkling models become 6\% to 12\% slower.
Speculative decoding removes no computation and costs throughput once
requests saturate the GPU
\citep{li2026packlooprowpackedselfspeculativedecoding}.

\paragraph{Sharing the KV cache of a later loop raises throughput under a memory limit.}
A looped model stores keys and values (KV) for every loop at every
position, and sharing the cache of the last loop has been proposed to
shrink it \citep{geiping2025scalingtesttimecomputelatent,
zhu2026scalinglatentreasoninglooped,
lu2026recencywrongaxisnegativeresult}.
Each model writes its own solutions to 128 GSM8K questions with every
position running all loops, but later tokens read only one loop's cache at
earlier positions (\cref{fig:serving}c).
The first loop's cache costs 5 to 48 points of accuracy, so an early loop
that already holds the final prediction of most tokens has not yet written
what later tokens read (\cref{fig:layers}c).
In every model, the cache of some later loop loses at most 3.1 points, and
the last loop is not always the best source, as both Ouro models lose a
single question with the loop-2 cache but 9 and 8 with that of loop 4.
In serving, generated tokens keep the cache of one such loop.
With each method at its best concurrency under the same memory budget,
sharing raises throughput by 2\% to 32\% in 23 of the 24 combinations of
model and memory budget (\cref{fig:serving}d).
On 512 other GSM8K questions, averaged over the budgets, sharing changes
accuracy by $-3.8$ to $+1.0$ points in the seven models that solve these
questions, whereas speculative decoding stays within one point
(\cref{fig:serving}e).

\paragraph{Combining speculative decoding and KV sharing gives the largest gains under tight memory.}
The two methods act on different resources and can be applied together
\citep{ha2026wavefrontdecodingparallelizedselfspeculative,
fu2026loopcacheacceleratinglongcontextselfspeculative}.
Under the same memory budget, the combined method achieves higher
throughput than either method alone in 13 of the 24
combinations (\cref{fig:serving}f), by 18\% to 33\% at
the tightest budgets of Huginn, Parcae, and the two Ouro models, where
throughput reaches 1.5 to 1.8 times the baseline.
For the three Inkling models the combined method is 5\% to 15\% slower than sharing
alone, and within 3\% of it for Inkling-V once the draft and its
verification read the same shared cache.

\section{Related Work}
\label{sec:related}

\paragraph{Looped Transformers and stepwise computation.}
In theory, a looped Transformer can execute iterative algorithms and
simulate the steps of a CoT
\citep{giannou2023loopedtransformersprogrammablecomputers,
saunshi2025reasoninglatentthoughtspower}.
Looped models trained from scratch on algorithmic and multi-hop tasks
learn such computation
\citep{yang2024loopedtransformersbetterlearning,
fu2026discolooploopingdiscreteembeddings}, and more test-time loops raise
their accuracy on longer inputs, deeper compositions, and hard puzzles
\citep{fan2025loopedtransformerslengthgeneralization,
kohli2026loopthinkgeneralize,
li2026scalingtensthousandstesttime}.
Their training tasks demand iteration, whereas we study language
pretraining, where no task fixes the number of steps.

\paragraph{Latent dynamics and the use of depth.}
\citet{blayney2026mechanisticanalysisloopedreasoning} find that in many
looped language models each layer converges to its own fixed point and
repeats the same stages of inference in every loop.
Related studies compare input injection, recurrent-state layouts, and
training loop schedules
\citep{huang2026loopedmodelsrighti, huang2026loopedmodelsrightii,
olszowiec2026monitoringlatentreasoninglooped}.
We also find repeating layer statistics, yet the state may drift or cycle
while predictions still stabilize.
In non-looped LLMs, late layers mainly refine the current prediction, and
the depth in use does not grow with hops or task difficulty
\citep{csordas2025languagemodelsusedepth,
hu2025affectseffectivedepthlarge,
queipodellano2026attentionsinkscompressionvalleys}.
Loops share both properties and also build for later tokens.

\paragraph{Test-time scaling and efficient decoding.}
Recent looped models reportedly shorten the CoT as loops are added
\citep{fishman2026dory104bloopednormalizedgpt, zhipu2026glm54}, while
\citet{you2026improvingtesttimescalingadaptive} find that looped models
trail their non-looped baseline at matched compute and that many tokens
do not benefit from extra loops.
For efficient decoding, prior work assigns loop counts per token or exits
early
\citep{bae2025mixtureofrecursionslearningdynamicrecursive,
you2026improvingtesttimescalingadaptive,
lee2026sparselayerscriticalscaling}, adapts self-speculative decoding
\citep{elhoushi2024layerskipenablingearlyexit} to draft from early loops
\citep{cho2026loopspecpipelinedselfspeculativedecoding,
li2026packlooprowpackedselfspeculativedecoding}, lets later tokens read
the KV cache of a single loop
\citep{geiping2025scalingtesttimecomputelatent,
zhu2026scalinglatentreasoninglooped,
huang2026loopedmodelsrightii,
lu2026recencywrongaxisnegativeresult}, and combines the two
\citep{ha2026wavefrontdecodingparallelizedselfspeculative,
fu2026loopcacheacceleratinglongcontextselfspeculative}.
We use these methods to test what refinement implies for serving.

\section{Conclusion}

In this paper we investigated what loops compute in pretrained looped language
models and whether they can replace CoT.
Loops do not generally correspond one-to-one to reasoning steps, and longer chains need more loops only on in-context lookups.
A loop refines an existing prediction far more often than it
changes it, and later loops read intermediate results while they refine.
Predictions stabilize under different latent dynamics, and late
loops keep building representations for later tokens.
Loops can shorten a CoT, and at matched compute a longer CoT is more accurate.
This motivates allocating the loop and token budget jointly, drafting
tokens from early loops, and sharing the KV cache of one later loop.
Our study is limited to open-weight models.
The reasoning tasks are multi-hop fact questions and math
problems, and other domains remain to be tested.
Future work could explore looped models whose reasoning capabilities scale with recurrence depth.


% Authors are kindly asked to make their submissions as accessible as possible
% for everyone including people with disabilities and sensory or neurological
% differences. Tips of how to achieve this and what to pay attention to will be
% provided on the conference website \url{http://icml.cc/}.

% \section*{Software and Data}

% If a paper is accepted, we strongly encourage the publication of software and
% data with the camera-ready version of the paper whenever appropriate. This can
% be done by including a URL in the camera-ready copy. However, \textbf{do not}
% include URLs that reveal your institution or identity in your submission for
% review. Instead, provide an anonymous URL or upload the material as
% ``Supplementary Material'' into the OpenReview reviewing system. Note that
% reviewers are not required to look at this material when writing their review.

% % Acknowledgements should only appear in the accepted version.
% \section*{Acknowledgements}

% \textbf{Do not} include acknowledgements in the initial version of the paper

% If a paper is accepted, the final camera-ready version can (and usually should)
% include acknowledgements.  Such acknowledgements should be placed at the end of
% the section, in an unnumbered section that does not count towards the paper
% page limit. Typically, this will include thanks to reviewers who gave useful
% comments, to colleagues who contributed to the ideas, and to funding agencies
% and corporate sponsors that provided financial support.

\newpage
% \section*{AI Use Statement}

% We used language models to polish author-written text, write code, and generate figures based on experimental results. All outputs were reviewed by the authors, who take full responsibility for the content, code, and figures presented in this paper.

% \section*{Impact Statement}

% This paper presents work whose goal is to advance the field of Machine Learning. There are many potential societal consequences of our work, none
% which we feel must be specifically highlighted here.


\bibliography{example_paper}
\bibliographystyle{icml2027}

%%%%%%%%%%%%%%%%%%%%%%%%%%%%%%%%%%%%%%%%%%%%%%%%%%%%%%%%%%%%%%%%%%%%%%%%%%%%%%%
%%%%%%%%%%%%%%%%%%%%%%%%%%%%%%%%%%%%%%%%%%%%%%%%%%%%%%%%%%%%%%%%%%%%%%%%%%%%%%%
% APPENDIX
%%%%%%%%%%%%%%%%%%%%%%%%%%%%%%%%%%%%%%%%%%%%%%%%%%%%%%%%%%%%%%%%%%%%%%%%%%%%%%%
%%%%%%%%%%%%%%%%%%%%%%%%%%%%%%%%%%%%%%%%%%%%%%%%%%%%%%%%%%%%%%%%%%%%%%%%%%%%%%%
\newpage
\appendix
\onecolumn
\section{Experimental Setup}
\label{app:setup}

% \begin{table}[h]
%   \centering
%   \caption{Models and their default loop counts. Inkling-F is trained with
%   three loops only. Inkling-V is trained with one to five loops, and we use
%   five, the largest count it was trained with.}
%   \label{tab:models}
%   \begin{tabular}{llr}
%     \toprule
%     Name & Open-weight model & Default loops \\
%     \midrule
%     Ouro-1.4B & \texttt{ouro-1.4b} & 4 \\
%     Ouro-2.6B & \texttt{ouro-2.6b} & 4 \\
%     Huginn & \texttt{huginn-0125} & 32 \\
%     Parcae & \texttt{parcae-770m} & 8 \\
%     Dory & \texttt{dory1.0-4b-bf16} & 2 \\
%     Inkling-F & \texttt{inkling-2-mini} & 3 \\
%     Inkling-V & \texttt{tml-d24-varloop-research} & 5 \\
%     \bottomrule
%   \end{tabular}
% \end{table}

\begin{table*}[h]
  \centering
    \caption{
      Models and loop configurations used in our experiments.
      Layer counts are listed as before / within / after the loop.
      The three Inkling models use sparse MoE with 8 of 128 experts
      activated per token, accounting for 24.5B of their 26.4B
      total parameters across all experts.
      Inkling-B is the model before the post-training that gave
      Inkling-F, and Inkling-V runs at the three loops of its released
      configuration.
    }
  \label{tab:models}
  \resizebox{\textwidth}{!}{
  \begin{tabular}{llrcrrr}
    \toprule
    Name & Open-weight model & Parameters
    & Layers (before / loop / after)
    & Hidden size & Default loops & Layer executions \\
    \midrule
    Ouro-1.4B
      & \texttt{ouro-1.4b}
      & 1.4B & 0 / 24 / 0 & 2048 & 4 & 96 \\
    Ouro-2.6B
      & \texttt{ouro-2.6b}
      & 2.6B & 0 / 48 / 0 & 2048 & 4 & 192 \\
    Huginn
      & \texttt{huginn-0125}
      & 3.5B & 2 / 4 / 2 & 5280 & 32 & 132 \\
    Parcae
      & \texttt{parcae-770m}
      & 0.77B & 6 / 6 / 6 & 1280 & 8 & 60 \\
    Dory
      & \texttt{dory1.0-4b-bf16}
      & 4.0B & 8 / 20 / 8 & 2560 & 2 & 56 \\
    Inkling-B
      & \texttt{inkling-2-mini-base}
      & 26.4B (MoE) & 6 / 12 / 6 & 2304 & 3 & 48 \\
    Inkling-F
      & \texttt{inkling-2-mini}
      & 26.4B (MoE) & 6 / 12 / 6 & 2304 & 3 & 48 \\
    Inkling-V
      & \texttt{tml-d24-varloop-research}
      & 26.4B (MoE) & 6 / 12 / 6 & 2304 & 3 & 48 \\
    \bottomrule
  \end{tabular}}
\end{table*}

\begin{table}[h]
  \begin{minipage}[t]{0.42\textwidth}
    \centering
    \caption{Correct answers at the default loop count.
    Random guessing gives 44 of the 220 five-option fact chains.}
    \label{tab:accuracy}
    \begin{tabular}{lrr}
      \toprule
      Name & Fact chains (220) & Math (714) \\
      \midrule
      Ouro-1.4B & 133 & 171 \\
      Ouro-2.6B & 148 & 233 \\
      Huginn & 63 & 50 \\
      Parcae & 44 & 18 \\
      Dory & 128 & 261 \\
      Inkling-B & 135 & 469 \\
      Inkling-F & 154 & 457 \\
      Inkling-V & 168 & 435 \\
      \bottomrule
    \end{tabular}
  \end{minipage}
  \hfill
  \begin{minipage}[t]{0.54\textwidth}
    \centering
    \setlength{\tabcolsep}{4.5pt}
    \caption{Accuracy (\%) of a separate hop probe for each loop on the
    three-hop lookups. Random guessing gives 20\%.}
    \label{tab:probe}
    \begin{tabular}{llrrrr}
      \toprule
      Name & Entity & Loop 1 & Loop 2 & Loop 3 & Loop 5 \\
      \midrule
      Inkling-B & Second hop & 20 & 24 & 58 & 32 \\
                & Third hop & 19 & 20 & 51 & 41 \\
      \addlinespace
      Inkling-F & Second hop & 19 & 27 & 93 & -- \\
                & Third hop & 21 & 26 & 87 & -- \\
      \addlinespace
      Inkling-V & Second hop & 23 & 42 & 65 & 72 \\
                & Third hop & 27 & 43 & 61 & 68 \\
      \bottomrule
    \end{tabular}
  \end{minipage}
\end{table}

\paragraph{Models.}
We study the eight looped models in \cref{tab:models} from five families.
\cref{tab:accuracy} shows the accuracy of each model.
In the training-schedule
experiment we further train 18M parameters inside the shared
layers of Inkling-F on GSM8K solutions with two seeds.
Each update reads two windows of 64 tokens with AdamW at a learning rate
of $3 \times 10^{-4}$.
Schedules with a fixed loop count run 192 updates and are also measured
after 96, and the mixed schedule runs 96.
The stepwise control is a small looped Transformer.
It has a single cross-attention head, queries the
relation table of the prompt at every loop, and is supervised only on the
final entity.
The loop-by-layer measurements add three non-looped LLMs as references,
Qwen3-1.7B and Qwen3-4B \citep{yang2025qwen3technicalreport} and
SmolLM2-1.7B \citep{allal2025smollm2smolgoesbig}.

\paragraph{Hardware.}
All experiments run on one server with 8 NVIDIA L20X GPUs, and each
process uses a single GPU.
Serving experiments use BF16 weights.
Throughput counts every output token in a window of at least 60
seconds after warm-up, latency is measured on the same 128 questions.
Equal-memory comparisons run each method at its highest-throughput
concurrency within a memory budget.
The budgets add the KV cache of 8, 32, and 96 baseline requests to the memory each model uses independently of its requests, capped at 120 GiB.

\paragraph{Inference engine.}
We run the looped models with \texttt{vllm-rlt} \cite{vllmrlt2026}, an inference engine for
looped language models.
It schedules computation loop by loop and keeps a paged KV cache whose
layout across loops can be configured.
For serving, it batches requests continuously and decodes greedily.
With KV sharing, the prompt keeps the cache of every loop and generated
tokens keep that of one loop, which is loop 2 for Ouro and Dory, loop 3
for Parcae and the Inkling models, and loop 16 for Huginn.
For the Inkling models, we also wrote an attention kernel in which the
draft and its verification read the same shared cache without copying it.
At unchanged concurrency, it raises the throughput of the two methods
together by 28\% to 55\%.
When all four settings of Inkling-V use this kernel and choose their own
concurrency, sharing raises throughput by 10\%, 13\%, and 6\% at the three
budgets, and adding speculative decoding to sharing changes it by $+2\%$,
$-2\%$, and $-3\%$.
The software stack is PyTorch 2.8.0, Triton 3.4.0, Transformers
5.24.1.

\clearpage
\begin{table}[!ht]
  \centering
  \footnotesize
  \caption{Evaluation data. \Cref{fig:tasks} illustrates the first five tasks.}
  \label{tab:data}
  \begin{tabular*}{\linewidth}{@{\extracolsep{\fill}}lp{0.65\linewidth}l@{}}
    \toprule
    Task & Sample & Figures \\
    \midrule
    Three-hop lookups
      & Two queries per table, with 2,000 training, 500 development, and 500 test tables.
      & \ref{fig:multihop}a \\
    \addlinespace[2pt]
    Lookups by hop
      & 500 questions per chain length (1--10 hops), with 50 rows per hop.
      & \ref{fig:multihop}b \\
    \addlinespace[2pt]
    Fact chains
      & 220 unedited MQuAKE-CF-3k chains \citep{zhong2024mquakeassessingknowledgeediting}
        (72 two-hop, 92 three-hop, 56 four-hop) and 644 single-fact questions.
      & \ref{fig:multihop}d, \ref{fig:settled}a,b \\
    \addlinespace[2pt]
    Two-hop pairs
      & 128 MQuAKE pairs. We select the bridge edit on 40 and test on 88.
      & \ref{fig:multihop}e,f \\
    \addlinespace[2pt]
    Math problems
      & 519 GSM8K \citep{cobbe2021trainingverifierssolvemath} and
        195 SVAMP \citep{patel2021nlpmodelsreallyable} questions.
      & \ref{fig:refine}b, \ref{fig:multihop}c, \ref{fig:settled}c \\
    \addlinespace[2pt]
    Generated solutions
      & Each model writes its own solutions to the same 48 GSM8K questions.
      & \ref{fig:refine}a, \ref{fig:dynamics}b,d \\
    Extended sample
      & 663 of Inkling-V's 714 math solutions end before the 768-token limit.
      & \ref{fig:supp-refine}a \\
    \addlinespace[2pt]
    State dynamics
      & ARC-Challenge \citep{clark2018thinksolvedquestionanswering} and GSM8K.
        We use 8 prompts per dataset for 128 loops and 16 per dataset for 64 loops.
      & \ref{fig:dynamics}a,c, \ref{fig:steering}d \\
    \addlinespace[2pt]
    Layer analysis
      & 8,677 GSM8K solutions and 4,096 texts each from WikiText-103
        \citep{merity2016pointersentinelmixturemodels}, 2WikiMultihopQA
        \citep{ho2020constructingmultihopqadataset}, and MuSiQue
        \citep{trivedi2022musiquemultihopquestionssinglehop}.
      & \ref{fig:layers} \\
    \addlinespace[2pt]
    CoT budgets
      & The same 128 GSM8K questions at every budget.
      & \ref{fig:efficiency} \\
    Serving
      & 256 GSM8K questions for tuning concurrency and 512 for evaluation,
        with three examples per prompt and a 256-token output limit.
      & \ref{fig:serving}d--f \\
    \bottomrule
  \end{tabular*}
\end{table}

\begin{figure}[!ht]
  \centering
  \setlength{\fboxsep}{4pt}
  % #1 width as a fraction of the text width, #2 height, #3 title, #4 prompt, #5 chain
  \newcommand{\taskbox}[5]{%
    \fbox{\begin{minipage}[t][#2][t]{\dimexpr#1\textwidth-2\fboxsep-2\fboxrule\relax}
      \raggedright\scriptsize
      {\footnotesize\textbf{#3}}\par\vspace{3pt}
      {\ttfamily #4\par}
      \vfill
      {\color{black!60}#5\par}
    \end{minipage}}}
  \taskbox{0.655}{3.25cm}{(a) Three-hop lookup}{%
    David -> white, Clara -> black, Bob -> blue, Alice -> green, Emma -> red\\
    red -> copper, white -> iron, black -> gold, blue -> tin, green -> silver\\
    copper -> Oslo, silver -> Tokyo, iron -> Lima, tin -> Bern, gold -> Rome\\
    Follow the mappings in order. Where does Alice end up?\\
    A. Tokyo\ \ B. Lima\ \ C. Oslo\ \ D. Rome\ \ E. Bern\\
    Answer:}{%
    Alice $\rightarrow$ green $\rightarrow$ silver $\rightarrow$ Tokyo.
    The paired query starts from Emma, who ends up in Oslo through red and
    copper.}
  \hfill
  \taskbox{0.325}{3.25cm}{(b) Lookup by hop (two hops)}{%
    === Person -> Island ===\\
    Zach: Sunwave \textrm{\emph{(and 49 more rows)}}\\
    === Island -> Mineral === \textrm{\emph{(50 rows)}}\\
    QUESTION: Using the tables above, starting from Kate, follow the chain:
    Person -> Island -> Mineral. What is the final result?\\
    A. Woodonyx\ \ B. Lysite\ \ C. Perstone\ \ D. Wrendust\ \ E. Lakespar}{%
    Kate $\rightarrow$ Lysrock $\rightarrow$ Perstone.}

  \vspace{4pt}
  \taskbox{0.32}{2.85cm}{(c) Fact chain (three hops)}{%
    What is the continent where the headquarters of Jason Blum's employer
    is located?\\
    A. North America\ \ B. Asia\ \ C. Oceania\ \ D. South America\ \ E. Europe}{%
    Jason Blum $\rightarrow$ Blumhouse Productions $\rightarrow$ Los Angeles
    $\rightarrow$ North America.}
  \hfill
  \taskbox{0.32}{2.85cm}{(d) Two-hop pair}{%
    Which country does the author of ``Sin City'' come from?\\[3pt]
    What country does the author of The Marriage of Figaro come from?}{%
    Sin City $\rightarrow$ Frank Miller $\rightarrow$ United States of
    America. The Marriage of Figaro $\rightarrow$ Pierre Beaumarchais
    $\rightarrow$ France.}
  \hfill
  \taskbox{0.32}{2.85cm}{(e) Math word problem}{%
    Maddison has 5 boxes with 50 marbles in each box. Then she gets 20
    marbles from her friend. How many marbles does she have now?\\
    The answer is}{%
    Two steps: $5 \times 50 = 250$, then $250 + 20 = 270$.}
  \caption{\textbf{One question from each reasoning task.}
  Grey text gives the chain of entities or the solution steps, which the
  prompt does not contain.
  The tables in (b) are abridged, and the options in (a) to (c) are set on
  one line.}
  \label{fig:tasks}
\end{figure}

\begin{figure}[!ht]
  \centering
  \includegraphics[width=\textwidth]{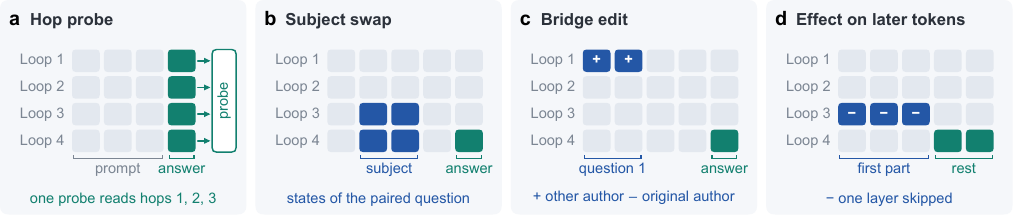}
  \caption{\textbf{Where the probe and the interventions act.}
  Each grid shows the looped states of one prompt, with one row per loop and
  one column per token position. Blue states are changed and green states
  are read.
  \textbf{(a)} One probe reads the answer-position state after every loop.
  \textbf{(b)} The subject-token states are replaced by those of the paired
  question after a given loop and every later one, here loop 3.
  \textbf{(c)} A steering vector is added to the states of the first question
  after loop 1.
  \textbf{(d)} One layer execution is skipped on the first part of a text,
  and the loss is scored on the rest.}
  \label{fig:interventions}
\end{figure}

\clearpage
\begin{table}[!ht]
  \centering
  \footnotesize
  \caption{Scoring rules and controls. \Cref{fig:interventions} shows where we read or modify hidden states.}
  \label{tab:measures}
  \begin{tabular*}{\linewidth}{@{\extracolsep{\fill}}lp{0.715\linewidth}l@{}}
    \toprule
    Measure & Procedure & Reference \\
    \midrule
    Token updates
      & Hold each prefix fixed and pool updates over token positions and loops 2 through $T$.
      & \ref{fig:refine}a \\
    Numeric answers
      & Decode greedily and score each complete number including termination.
        Match by dataset, digit count, and steps (2, 3, or 4--6). Bootstrap over questions.
      & \ref{fig:refine}b, \ref{fig:supp-refine}b \\
    \addlinespace[2pt]
    Hop probe
      & Fit one ridge regression per model on answer-position states pooled across loops.
      & \ref{fig:multihop}a \\
    Subject swap
      & Include only questions answered correctly before the swap.
      & \ref{fig:multihop}e \\
    Bridge edit
      & Compare the edit with a random orthogonal vector of the same norm.
      & \ref{fig:multihop}f \\
    \addlinespace[2pt]
    Output change
      & Measure total variation between successive predictions on 450 math problems.
        Rank correlations control for question length, step count, and dataset.
      & \ref{fig:settled}d \\
    Later tokens
      & Split at the end of the prompt or after 128 WikiText words.
        Sum positive mean loss increases across cells on 3,072 texts
        (768 for Ouro-2.6B, Huginn, and Inkling-V).
      & \ref{fig:layers}c \\
    Stable positions
      & Before skipping, match top-1 at $T{-}1$ and $T$ or at 75\% and 100\% depth in Qwen.
      & Sec.~\ref{sec:training} \\
    Period-3 cycle
      & Among lags 1--5, lag 3 must give the smallest median relative distance over loops 34--63.
      & \ref{fig:steering}d \\
    CoT cost
      & Count two FLOPs per multiply--accumulate in a single KV-cached pass.
      & \ref{fig:efficiency}b \\
    \bottomrule
  \end{tabular*}
\end{table}

\section{Additional Results}
\label{app:results}

\begin{figure}[!ht]
  \centering
  \includegraphics[width=0.48\textwidth]{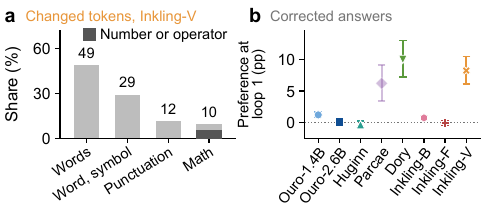}
  \caption{\textbf{Most token changes involve lexical choices, and the initial
  preference is largest in Dory and Inkling-V.}
  \textbf{(a)} The 16,228 top-1 tokens that the loops of Inkling-V change
  in its own solutions, by kind. Dark: a number or an arithmetic operator.
  \textbf{(b)} Mean initial preference for the correct answer among the math
  answers corrected by loops, with 95\% intervals. Parcae (faded) corrects
  nine answers.}
  \label{fig:supp-refine}
\end{figure}

\textbf{Refinement.}
Of Inkling-V's 18 corrections with a stepwise trace, 14 also show refinement (\cref{fig:refine}b).
In 49\% of the 16,228 token changes of Inkling-V one word replaces another, 29\% exchange a word
and a symbol, 12\% involve only punctuation or spacing, and 6\% involve a number or an
arithmetic operator (\cref{fig:supp-refine}a).

\textbf{Fact chains.}
One loop answers 90 of the 220 chains in Ouro-2.6B and in Inkling-B.
Asked alone as one-hop questions, the facts of the chains gain 43, 38, 65, and 30 points in
Ouro-1.4B, Ouro-2.6B, Inkling-F, and Inkling-B from one loop to $T$ loops, and the chains
gain 37, 27, 49, and 20.
Of the 154 chains whose every fact Inkling-V answers after one loop, it answers 95 after one loop
and 123 after three.

\textbf{Math by steps.}
In Dory, accuracy on four- to six-step solutions comes within a point of its peak at loop 6, later
than accuracy on two-step solutions, with 14 of 93 questions correct against 12 at $T$
loops.

\textbf{Hop probes.}
With separate probes, accuracy on hops 2 and 3 increases most from
loop 2 to loop 3 in both Inkling-F and Inkling-V (\cref{tab:probe}).
With shuffled labels, the shared probe scores 17--21\% (chance 20\%).

\textbf{Bridge edits.}
Inkling-V selects the answer implied by the edit in 71 of 109 cases
where it names the new entity and in 18 of the other 67 (\cref{fig:multihop}f).

\section{Additional Figures}
\label{app:figures}

\begin{figure}[!ht]
  \centering
  \begin{minipage}[t]{0.48\textwidth}
    \vspace{0pt}
    \centering
    \includegraphics[width=\linewidth]{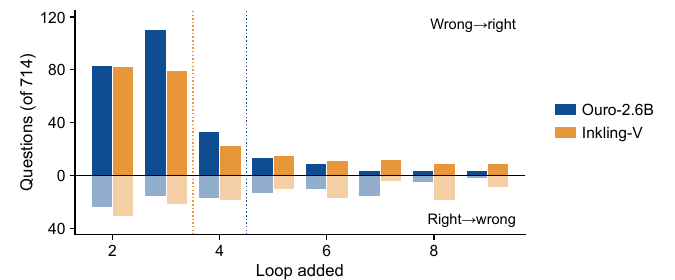}
    \caption{\textbf{Where the gains on the math questions end.}
    Questions that turn from wrong to right or from right to wrong
    with each added loop, for Ouro-2.6B and Inkling-V. Dotted lines mark the
    default loop count.}
    \label{fig:supp-multihop}
  \end{minipage}
  \hfill
  \begin{minipage}[t]{0.48\textwidth}
    \vspace{0pt}
    \centering
    \includegraphics[width=\linewidth]{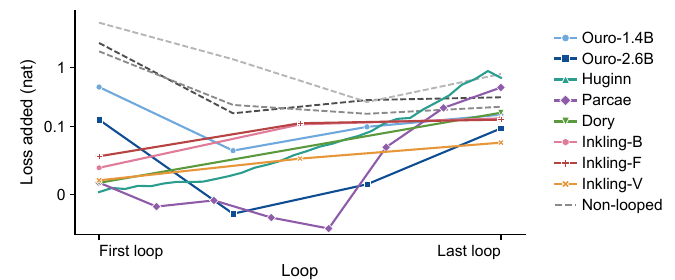}
    \caption{\textbf{Skip effect by loop.}
    Loss added by skipping one layer execution, averaged among the layers of a loop. Non-looped models are split into four depth segments.}
    \label{fig:supp-steering}
  \end{minipage}
\end{figure}

\end{document}